\pdfoutput=1
\documentclass{article}
\usepackage{microtype}
\usepackage{graphicx}
\usepackage{booktabs}
\usepackage{hyperref}

\usepackage{times}
\usepackage{fancyhdr}
\usepackage{xcolor}
\usepackage{algorithm}
\usepackage{algorithmic}
\usepackage{natbib}
\usepackage{forloop}
\usepackage{url}
\usepackage{caption}
\makeatletter

\ifdefined\hypersetup
  \definecolor{mydarkblue}{rgb}{0,0.08,0.45}
  \hypersetup{
    pdftitle={},
    pdfsubject={},
    pdfkeywords={},
    pdfborder=0 0 0,
    pdfpagemode=UseNone,
    colorlinks=true,
    linkcolor=mydarkblue,
    citecolor=mydarkblue,
    filecolor=mydarkblue,
    urlcolor=mydarkblue,
    }
\fi

\pdfpagewidth=\paperwidth
\pdfpageheight=\paperheight

 \twocolumn
\def\addcontentsline#1#2#3{}

\def\icmltitlerunning#1{\gdef\@icmltitlerunning{#1}}

\long\def\icmltitle#1{
   \ifx\undefined\@icmltitlerunning\gdef\@icmltitlerunning{#1}
   \fi

  \ifdefined\hypersetup
     \hypersetup{pdftitle={#1}}
   \fi

    \thispagestyle{plain}

    {\center\baselineskip 18pt
      \toptitlebar{\Large\bf #1}\bottomtitlebar}
}

\gdef\icmlfullauthorlist{}
\newcommand\addstringtofullauthorlist{\g@addto@macro\icmlfullauthorlist}
\newcommand\addtofullauthorlist[1]{\ifdefined\icmlanyauthors\addstringtofullauthorlist{, #1}\else\addstringtofullauthorlist{#1}\gdef\icmlanyauthors{1}\fi\ifdefined\hypersetup\hypersetup{pdfauthor=\icmlfullauthorlist}\fi
}

\def\toptitlebar{\hrule height1pt \vskip .25in}
\def\bottomtitlebar{\vskip .22in \hrule height1pt \vskip .3in}

\newenvironment{icmlauthorlist}{\setlength\topsep{0pt}
  \setlength\parskip{0pt}
  \begin{center}
    }{\end{center}
}

\newcounter{@affiliationcounter}
\newcommand{\@pa}[1]{\ifcsname the@affil#1\endcsname
  \else
    \ifcsname @icmlsymbol#1\endcsname
    \else
      \stepcounter{@affiliationcounter}\newcounter{@affil#1}\setcounter{@affil#1}{\value{@affiliationcounter}}\fi
  \fi\ifcsname @icmlsymbol#1\endcsname
    \textsuperscript{\csname @icmlsymbol#1\endcsname\,}\else
    \textsuperscript{\arabic{@affil#1}\,}\fi
}

\newcommand{\icmlauthor}[2]{\mbox{\bf #1}\,\@for\theaffil:=#2\do{\@pa{\theaffil}} \addtofullauthorlist{#1}}

\newcommand{\icmlsetsymbol}[2]{\expandafter\gdef\csname @icmlsymbol#1\endcsname{#2}
}

\newcommand{\icmlaffiliation}[2]{\expandafter\gdef\csname @affilname\csname the@affil#1\endcsname\endcsname{#2}}

\newcommand{\icmlcorrespondingauthor}[2]{\gdef\icmlcorrespondingauthor@text{#1 \textless{}#2\textgreater{}}
}

\newcommand{\icmlEqualContribution}{\textsuperscript{*}Equal contribution }

\newcounter{@affilnum}
\newcommand{\printAffiliationsAndNotice}[1]{\stepcounter{@affiliationcounter}{\let\thefootnote\relax\footnotetext{\hspace*{-\footnotesep}#1\forloop{@affilnum}{1}{\value{@affilnum} < \value{@affiliationcounter}}{
        \textsuperscript{\arabic{@affilnum}}\csname @affilname\the@affilnum\endcsname
      }.{ }Correspondence to: \icmlcorrespondingauthor@text.
    }
  }
}

\def\icmlkeywords#1{\ifdefined\hypersetup
      \hypersetup{pdfkeywords={#1}}
    \fi
}

\setcitestyle{authoryear,round,citesep={;},aysep={,},yysep={;}}

\renewenvironment{abstract}
{\centerline{\large\bf Abstract}
  \vspace{-0.12in}\begin{quote}}
    {\par\end{quote}\vskip 0.12in}

\def\@startsection#1#2#3#4#5#6{\if@noskipsec \leavevmode \fi
  \par \@tempskipa #4\relax
  \@afterindenttrue
  \ifdim \@tempskipa <\z@ \@tempskipa -\@tempskipa \fi
  \if@nobreak \everypar{}\else
    \addpenalty{\@secpenalty}\addvspace{\@tempskipa}\fi \@ifstar
  {\@ssect{#3}{#4}{#5}{#6}}{\@dblarg{\@sict{#1}{#2}{#3}{#4}{#5}{#6}}}}

\def\@sict#1#2#3#4#5#6[#7]#8{\ifnum #2>\c@secnumdepth
    \def\@svsec{}\else
    \refstepcounter{#1}\edef\@svsec{\csname the#1\endcsname}\fi
  \@tempskipa #5\relax
  \ifdim \@tempskipa>\z@
    \begingroup #6\relax
    \@hangfrom{\hskip #3\relax\@svsec.~}{\interlinepenalty \@M #8\par}
    \endgroup
    \csname #1mark\endcsname{#7}\addcontentsline
    {toc}{#1}{\ifnum #2>\c@secnumdepth \else
        \protect\numberline{\csname the#1\endcsname}\fi
      #7}\else
    \def\@svsechd{#6\hskip #3\@svsec #8\csname #1mark\endcsname
      {#7}\addcontentsline
      {toc}{#1}{\ifnum #2>\c@secnumdepth \else
          \protect\numberline{\csname the#1\endcsname}\fi
        #7}}\fi
  \@xsect{#5}}

\def\@sect#1#2#3#4#5#6[#7]#8{\ifnum #2>\c@secnumdepth
    \def\@svsec{}\else
    \refstepcounter{#1}\edef\@svsec{\csname the#1\endcsname\hskip 0.4em }\fi
  \@tempskipa #5\relax
  \ifdim \@tempskipa>\z@
    \begingroup #6\relax
    \@hangfrom{\hskip #3\relax\@svsec}{\interlinepenalty \@M #8\par}
    \endgroup
    \csname #1mark\endcsname{#7}\addcontentsline
    {toc}{#1}{\ifnum #2>\c@secnumdepth \else
        \protect\numberline{\csname the#1\endcsname}\fi
      #7}\else
    \def\@svsechd{#6\hskip #3\@svsec #8\csname #1mark\endcsname
      {#7}\addcontentsline
      {toc}{#1}{\ifnum #2>\c@secnumdepth \else
          \protect\numberline{\csname the#1\endcsname}\fi
        #7}}\fi
  \@xsect{#5}}

\def\section{\@startsection{section}{1}{\z@}{-0.12in}{0.02in}
  {\large\bf\raggedright}}
\def\subsection{\@startsection{subsection}{2}{\z@}{-0.10in}{0.01in}
  {\normalsize\bf\raggedright}}
\def\subsubsection{\@startsection{subsubsection}{3}{\z@}{-0.08in}{0.01in}
  {\normalsize\sc\raggedright}}
\def\paragraph{\@startsection{paragraph}{4}{\z@}{1.5ex plus
    0.5ex minus .2ex}{-1em}{\normalsize\bf}}
\def\subparagraph{\@startsection{subparagraph}{5}{\z@}{1.5ex plus
    0.5ex minus .2ex}{-1em}{\normalsize\bf}}

\def\footnoterule{\kern-3pt \hrule width 0.8in \kern 2.6pt }
\labelwidth\leftmargini\advance\labelwidth-\labelsep \labelsep 5pt

\def\@listi{\leftmargin\leftmargini}
\def\@listii{\leftmargin\leftmarginii
  \labelwidth\leftmarginii\advance\labelwidth-\labelsep
  \topsep 2pt plus 1pt minus 0.5pt
  \parsep 1pt plus 0.5pt minus 0.5pt
  \itemsep \parsep}
\def\@listiii{\leftmargin\leftmarginiii
  \labelwidth\leftmarginiii\advance\labelwidth-\labelsep
  \topsep 1pt plus 0.5pt minus 0.5pt
  \parsep \z@ \partopsep 0.5pt plus 0pt minus 0.5pt
  \itemsep \topsep}
\def\@listiv{\leftmargin\leftmarginiv
  \labelwidth\leftmarginiv\advance\labelwidth-\labelsep}
\def\@listv{\leftmargin\leftmarginv
  \labelwidth\leftmarginv\advance\labelwidth-\labelsep}
\def\@listvi{\leftmargin\leftmarginvi
  \labelwidth\leftmarginvi\advance\labelwidth-\labelsep}

\def\@normalsize{\@setsize\normalsize{11pt}\xpt\@xpt}
\def\small{\@setsize\small{10pt}\ixpt\@ixpt}
\def\footnotesize{\@setsize\footnotesize{10pt}\ixpt\@ixpt}
\def\scriptsize{\@setsize\scriptsize{8pt}\viipt\@viipt}
\def\tiny{\@setsize\tiny{7pt}\vipt\@vipt}
\def\large{\@setsize\large{14pt}\xiipt\@xiipt}
\def\Large{\@setsize\Large{16pt}\xivpt\@xivpt}
\def\LARGE{\@setsize\LARGE{20pt}\xviipt\@xviipt}
\def\huge{\@setsize\huge{23pt}\xxpt\@xxpt}
\def\Huge{\@setsize\Huge{28pt}\xxvpt\@xxvpt}

\def\fnum@figure{Figure \thefigure}
\def\fnum@table{Table \thetable}
\makeatother
\usepackage{amsmath,amssymb,mathtools}
\usepackage{colortbl,tabularx,enumitem}
\definecolor{asyncColor}{HTML}{C35812}
\colorlet{asyncRow}{asyncColor!9}
\definecolor{commandColor}{HTML}{42567A}
\colorlet{tableHeader}{commandColor!12}
\definecolor{crossrefblue}{HTML}{005BBB}
\hypersetup{linkcolor=crossrefblue}
\newcommand{\method}{\textbf{\methodplain}}
\AddToHook{env/table/begin}{\let\method\methodplain}
\AddToHook{env/table*/begin}{\let\method\methodplain}
\newcommand{\lead}{\widehat{a}}
\newcommand{\tick}{\delta}
\newcommand{\gain}{G}
\icmltitlerunning{Keep Moving, Robot}
\AddToHook{env/algorithmic/begin}{\LinkTargetOff}
\begin{document}
\twocolumn[
  \icmltitle{Keep Moving, Robot}
  \icmlsetsymbol{equal}{*}
  \icmlsetsymbol{corresponding}{\textdagger}
  \begin{icmlauthorlist}
    \icmlauthor{Shihua Zhang}{nus,equal}
    \icmlauthor{Zhenxiong Tan}{nus,equal}
    \icmlauthor{Shizun Wang}{nus}
    \icmlauthor{Qiuhong Shen}{nus}
    \icmlauthor{Xinchao Wang}{nus,corresponding}
  \end{icmlauthorlist}
  \icmlaffiliation{nus}{National University of Singapore}
  \icmlcorrespondingauthor{Xinchao Wang}{\mbox{xinchao@nus.edu.sg}}
  \icmlkeywords{Robot-use agents, embodied AI, asynchronous execution, speculative decoding}
  \vskip 0.26in
  {\centering
  \includegraphics[trim=8 8 8 8,width=\textwidth]{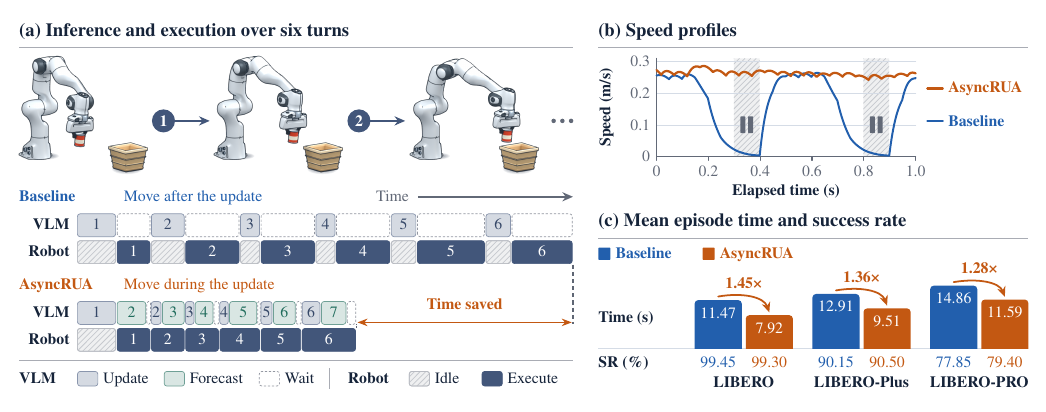}
  \captionof{figure}{Keeping the robot in motion. (a) Schematic of VLM inference and robot execution over six turns. The poses show the first two motions. Forecasts are numbered for the next turn. (b) Measured end-effector speed on LIBERO-Object~\citep{libero}, task 0, trial 15. Shading marks idle control steps under our synchronous baseline. (c) Mean episode time over all trials and success rate (SR) on three benchmarks~\citep{libero,plus,pro}. Arrows show the speedup over the baseline.}
  \label{fig:teaser}
}
  \vskip 0.2in
]
\printAffiliationsAndNotice{\icmlEqualContribution\textsuperscript{\textdagger}Corresponding author }

\begin{abstract}
Vision-language models (VLMs) have emerged as native robot-use agents (RUAs).
Given camera views, robot states, and a language instruction, an RUA can directly generate one end-effector (EEF) command per inference.
In a typical synchronous loop, the robot observes the effect of each motion and waits for the VLM to decode the next command, disrupting motion~\emph{continuity}.
Even if the VLM responds instantly, conventional controllers may still require the robot to stop at intermediate targets, compromising motion~\emph{smoothness}.
To keep the robot moving, we propose~\method{}, an asynchronous framework for native RUAs that improves both motion~\emph{continuity} and~\emph{smoothness}.
With~\mbox{\textbf{Speculative Forecasting}}, the VLM drafts the next command while the robot executes the current one.
The robot can thus start executing the forecast command while the VLM processes the new observation, reducing or even eliminating the wait between motions.
\linebreak[4]Since the forecast may be misaligned with the required command,~\mbox{\textbf{Command Correction}} uses the new observation to revise the forecast as needed.
Reusing the forecast as a draft for speculative decoding accelerates this correction.
Furthermore,~\textbf{Motion Blending} uses the same forecast to switch targets early, enabling smoother transitions between nearly aligned motions.
Together, these three components of~\mbox{\method{}} turn a native RUA's synchronous loop into an asynchronous one.
Experiments on LIBERO, LIBERO-Plus, and LIBERO-PRO show that~\textbf{\method{}} enables faster and smoother robot execution while maintaining comparable success rates.
The project page is available at~{\urlstyle{same}\url{https://suhzhang.github.io/AsyncRUA/}}.

\end{abstract}

\section{Introduction}
\label{sec:intro}

Recent work on~\emph{robot-use agents} (RUAs) has shown that vision-language models (VLMs) can perform a wide range of robotic tasks by following natural language instructions~\citep{liberoagent,easg,pear,fastrua,peargo}. Just as computer-use agents inspect screenshots to decide where to click~\citep{seeclick,cogagent,anthropiccu,openaicua,showui}, VLMs acting as~\emph{native robot-use agents} translate camera views and the measured robot state directly into motion commands~\citep{neso,spar}. In a setup used in recent work, the VLM generates one end-effector (EEF) command per inference~\citep{pear,turborua,spar,peargo}. Model inference and robot execution typically alternate in a synchronous loop.
After executing each command, the robot captures new images and reports its state, allowing the VLM to generate the next command based on the outcome of the motion.

This alternation forces the VLM and the robot to wait for each other. As illustrated in Figure~\ref{fig:teaser}(a), the VLM waits for the robot to complete the first motion and take a new observation. The robot, in turn, remains idle while the VLM decodes the second command. Over an episode, these pauses can account for much of the total time~\citep{ruabench}. Generating fewer tokens per turn~\citep{peargo,turborua,spar} can shorten each pause, but repeated pauses still disrupt motion~\emph{continuity}.
Furthermore, even if the VLM could decode the next command instantly, the controller in this synchronous loop would still require the EEF to settle at each intermediate target. As shown in Figure~\ref{fig:teaser}(b), the EEF speed of the synchronous baseline is already near zero when the wait for the VLM begins. Such rest-to-rest motion~\citep{siciliano2009robotics,lynch2017modern} forces the robot to decelerate and accelerate even when successive motions are nearly aligned, compromising motion~\emph{smoothness}.

Anticipating the next EEF command can address both problems. If the forecast is ready when the current motion ends, the robot can start the next motion without waiting for the VLM to process the new observation. With an earlier forecast, the controller can switch targets before the EEF comes to rest, smoothing the transition between nearly aligned motions. Many vision-language-action (VLA) policies~\citep{pi0,oft,fast} have planned ahead by predicting a sequence of actions, known as an action chunk~\citep{act,diffusionpolicy}. This allows asynchronous VLA methods to predict the next chunk while the robot executes the remaining actions in the current one~\citep{rtc,vlash}. In the synchronous loop (Figure~\ref{fig:teaser}(a)), however, a native RUA generates just one EEF command per inference, so the controller knows only the current target. The robot must slow down before the VLM receives the observation it needs to generate the next command. We therefore ask:~\emph{Can a native RUA anticipate the next command early enough to keep the robot moving continuously and smoothly?}

Our key insight is that the current command already tells us where the next motion is likely to start. By applying the command to the measured robot state, we can estimate the EEF pose and gripper state at the next turn (Section~\ref{sec:forecast}). The VLM can then use this estimate, the latest available camera views and the interaction history to forecast the next command while the robot is still moving. This actually can yield reasonably accurate forecasts (see Section~\ref{sec:analysis}).

Building on this insight, we propose~\method{}, a framework that enables a native RUA to keep the robot moving~\emph{continuously} and~\emph{smoothly}. It makes VLM inference and robot execution asynchronous while preserving the agent’s single-command interface. Let's consider the first two motions in Figure~\ref{fig:teaser}(a). With~\mbox{\textbf{Speculative Forecasting}}, the VLM drafts the second command while the robot executes the first. In this example, the forecast is ready before the first motion ends. As soon as the robot takes the next observation, it starts executing the forecast command. However, the scene may have changed, and the measured robot state may differ from the estimate. During execution,~\textbf{Command Correction} uses the same VLM to check the forecast against the new observation and revise the command as needed. Reusing the forecast as a draft for speculative decoding~\citep{leviathan,chen} speeds up this process. Starting the second motion while the VLM generates the update eliminates the wait between the two motions in this example, improving motion~\emph{continuity}.

The same forecast can also change how the first motion ends. When the two motions are nearly aligned,~\textbf{Motion Blending} allows the controller to switch the position target before the EEF reaches the first target. The robot can then take the next observation in motion. Avoiding the stop and restart at the intermediate target improves motion~\emph{smoothness} (Figure~\ref{fig:teaser}(b)).
As shown in Figure~\ref{fig:teaser}(c),~\method{} reduces mean episode time while maintaining comparable success rates across LIBERO~\citep{libero}, LIBERO-Plus~\citep{plus} and LIBERO-PRO~\citep{pro}.

In summary, our main contributions are as follows.
\begin{itemize}[topsep=0pt,partopsep=0pt,itemsep=6pt,parsep=0pt]
  \item We show that a frozen VLM can use the current motion's target to anticipate the next command.
  \item We propose~\mbox{\method{}}, a framework that improves motion~\emph{continuity} and~\emph{smoothness} by enabling asynchronous execution in native RUAs.
  \item We introduce Speculative Forecasting to overlap VLM inference with robot execution, Command Correction to revise misaligned forecasts using new observations, and Motion Blending to smooth transitions between nearly aligned motions.
  \item Across three LIBERO benchmarks,~\method{} reduces mean episode time relative to the synchronous baseline while maintaining comparable success rates, enabling faster and smoother robot execution.
\end{itemize}
\section{Related Work}
\label{sec:related}

\paragraph{Robot-Use Agents.}
Language models can control robots by selecting skills~\citep{saycan,innermonologue,rart} or writing control programs~\citep{cap,progprompt,openrua}. Many RUAs let the model combine perception and motion primitives in code~\citep{pyrualean,captain,pyr}. Fast-RUA~\citep{fastrua}, for instance, pairs concise reasoning with Python calls to tools that locate and measure objects. In RobotUse~\citep{robotuse}, the agent selects targets and poses visually, while an execution backend handles motion planning and control. In native RUAs such as PEAR~\citep{pear} and Neso~\citep{neso}, the VLM generates EEF commands directly from a language instruction, camera views and the measured robot state. To reduce decoding time, PEAR-Go~\citep{peargo} penalizes reasoning that exceeds a per-turn token budget, while SPAR~\citep{spar} can generate commands without explicit reasoning. Other approaches increase the number of actions per inference. For example, Unified-RUA~\citep{unifiedrua} uses parallel queries to generate an entire trajectory segment in one forward pass. We study how to keep the robot moving continuously and smoothly when a native RUA generates one EEF command at a time.

\paragraph{Asynchronous Robot Execution.}
Asynchronous VLA policies predict the next action chunk while the robot executes the remaining actions in the current one~\citep{rtc,rtctrain,vlash,flashvla}. WM4VLA~\citep{wm4vla} anticipates what the robot will see when the next chunk begins, while SR-VLA~\citep{sr} uses the new observation to decide whether to revise the predicted actions. For RUAs, even a single EEF command can take several control steps to execute, giving the agent time to prepare for the next turn. Lento's RUAInfer~\citep{lento} encodes images as the robot settles, and SpecRUA~\citep{specrua} prepares placement queries to run on the next observation. In RoboParty's skydive-RUA~\citep{roboparty}, the model predicts the next command from the planned endpoint. The controller releases the forecast only after confirming that the robot has reached that endpoint. Having the next command ready can eliminate the wait for inference, yet the robot may still slow to a stop at the current target.

RUAs also use feedback to adjust ongoing motions. FlashRUA~\citep{flashrua} and Lento~\citep{lento} can interrupt execution and replan when they detect a disturbance. StreamRUA~\citep{streamrua} uses 3D object tracks to update the active waypoint during a reach. In RUAdive~\citep{ruadive}, visual grounding runs in parallel with action selection so the robot can adjust its path as new observations arrive. Given a sequence of waypoints from the VLM, Mosi-AI's Skydive StreamRUA~\citep{mosiai} blends compatible motions, while SuperServo~\citep{superservo} replans as the VLM revises the remaining waypoints. When a native RUA issues one EEF command at a time, however, the controller knows only the current target. Our insight is that forecasting the next command changes both when the next motion can begin and how the current one ends. In~\method{}, the robot can start the next motion while the VLM processes the new observation. The same forecast lets the controller switch targets before the EEF comes to rest, smoothing the transition between nearly aligned motions.

\paragraph{Speculative Decoding for Robot Control.}
Speculative decoding accelerates generation by verifying several draft tokens in parallel~\citep{leviathan,chen,loopmax}. The decoder can draw these tokens from recurring sequences~\citep{suffix,spar} or previously rejected branches~\citep{vspark}. For autoregressive VLAs~\citep{rt2,openvla}, Spec-VLA~\citep{specvla} relaxes token acceptance for similar motions, while TrailBlazer-R~\citep{trailblazer} assesses the similarity of complete actions. SAVE-WAM~\citep{save} uses new observations to detect trajectory deviations and trigger replanning. In SpecRUA~\citep{specrua}, the target agent decides whether to accept a proposed pre-grasp action before execution. In~\method{}, the robot can begin executing the forecast command while the VLM checks it against the new observation and revises it as needed. To speed up this process, the VLM reuses the forecast as a draft for speculative decoding.
\section{Method}
\label{sec:method}
\begin{figure*}[t]
\centering
\includegraphics[trim=8 8 8 8,width=\linewidth]{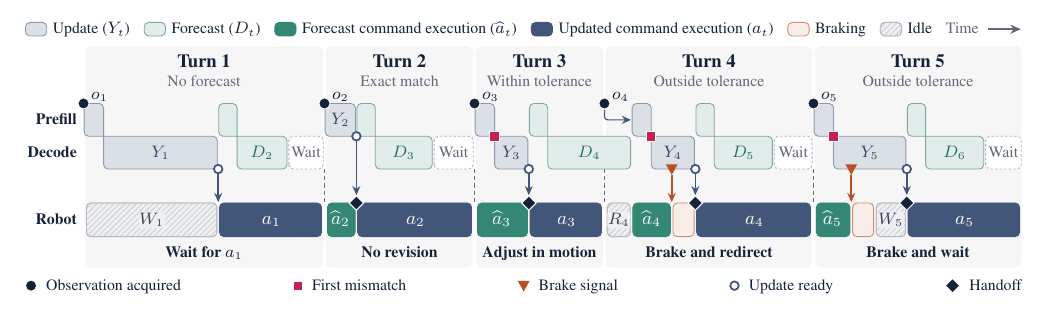}
\caption{\method{} over five illustrative turns.
On turn 1, the robot waits for the VLM to generate $Y_1$, which encodes the first command $a_1$. After this wait of $W_1$, the robot executes $a_1$ while the VLM drafts $D_2$ (\textbf{Speculative Forecasting}). On turn 2, $D_2$ is ready. The robot switches directly to the forecast command $\lead_2$ while the VLM generates the update $Y_2$ from the new observation $o_2$ (\mbox{\textbf{Command Correction}}). The VLM uses speculative decoding~\citep{leviathan,chen} to verify the draft tokens in parallel (prefill row). Here, all tokens match, so $Y_2=D_2$. The VLM starts forecasting $D_3$, and the controller applies $a_2$. On turn 3, the VLM retains any matching prefix of $D_3$, emits its own token at the first mismatch and continues generating $Y_3$. All fields remain within tolerance, so the robot adjusts its motion without braking. On turn 4, the robot waits $R_4$ for $D_4$ to finish. A completed field outside tolerance triggers braking, but the controller applies $a_4$ as redirection before the robot stops. On turn 5, the robot brakes to a stop and waits $W_5$ for $Y_5$. Prefill includes visual encoding for updates, while forecasts reuse visual features. When the current command $a_{t-1}$ and the forecast command $\lead_t$ specify nearly aligned motions, \textbf{Motion Blending} can switch targets early to smooth the transition.}
\label{fig:framework}
\end{figure*}

We first describe the synchronous baseline for native RUAs that generate one EEF command per inference (Section~\ref{sec:observation}). We then introduce the three components that make up~\method{}, our framework for asynchronous execution. To improve motion continuity, \mbox{Speculative Forecasting} predicts the next command while the robot executes the current one (Section~\ref{sec:forecast}). The robot can then start executing the forecast command while \mbox{Command Correction} checks and updates the command from the new observation (Section~\ref{sec:move}). To improve motion smoothness, Motion Blending uses the same forecast to switch targets early for nearly aligned motions (Section~\ref{sec:blending}). Finally, we analyze how these components affect idle time and execution time (Section~\ref{sec:time}).

\subsection{Problem Formulation}
\label{sec:observation}

We consider a native RUA whose VLM follows a language instruction by generating one EEF command per inference~\citep{pear}. In the synchronous loop, each turn begins with an observation and ends when the robot finishes executing the resulting command (Figure~\ref{fig:teaser}(a)). On turn $t$, the robot observes $o_t=(I_t,q_t)$, where $I_t$ contains the camera views and $q_t$ records the measured EEF pose and gripper state. Let $H_t$ denote the interaction history before turn $t$. We initialize $H_1$ with the system prompt containing the task instruction (Appendix~\ref{app:implementation}). Given $H_t$ and the new observation $o_t$, the VLM generates the~\emph{update} $Y_t$, a token sequence that encodes the EEF command $a_t$:
\begin{equation}
  Y_t = \pi_\theta(H_t,I_t,q_t), \qquad a_t = \mathcal P(Y_t),
  \label{eq:action}
\end{equation}
where $\pi_\theta$ denotes the VLM with parameters $\theta$ and $\mathcal P$ parses $Y_t$ into $a_t$. The command $a_t=(\Delta p_t,\Delta\phi_t,g_t)$ specifies an EEF translation $\Delta p_t$, an EEF rotation $\Delta\phi_t$ and a gripper command $g_t$. We write $q_t\oplus a_t$ for the target state obtained by applying $a_t$ to $q_t$. Appending $(o_t,Y_t)$ to $H_t$ gives the history $H_{t+1}$ for the next turn.

Both the target state and $H_{t+1}$ are thus available as soon as the update is complete. The EEF may take several control steps to reach the target pose and settle. In this loop, the VLM waits for the next observation during these steps. The robot then waits for the next update. We refer to the time the robot spends waiting for inference as~\emph{robot idle time}, or simply~\emph{idle time}. To reduce it, we use the available history and target state to anticipate the next command while the robot executes the current one.

\subsection{Speculative Forecasting}
\label{sec:forecast}

Consider turn $t>1$. Once the VLM has generated the update $Y_{t-1}$, it has the interaction history $H_t$ in Eq.~\eqref{eq:action} but still lacks the next observation $o_t=(I_t,q_t)$. Since $a_{t-1}$ specifies the intended change in EEF pose and gripper state, we can estimate the starting state of turn $t$ as $\widehat q_t=q_{t-1}\oplus a_{t-1}$. Given this estimate and the latest available camera views $I_{t-1}$, the same frozen VLM forecasts the next command as:
\begin{equation}
  D_t = \pi_\theta(H_t,I_{t-1},\widehat q_t), \qquad \lead_t = \mathcal P(D_t),
  \label{eq:forecast}
\end{equation}
where $D_t$ is the forecast token sequence and $\lead_t$ is the~\emph{forecast command}. On turn~1 in Figure~\ref{fig:framework}, the robot has~\emph{no forecast} and waits for $a_1$. While the robot executes $a_1$, the VLM uses the estimated state $\widehat q_2$ to generate $D_2$ and then waits for $o_2$. With $D_2$ ready at the start of turn~2, the robot can execute the provisional command $\lead_2$ while the same VLM generates $Y_2$ from $o_2$. The forecast $D_t$ and the update $Y_t$ each encode one EEF command for the same motion. The VLM begins generating $D_t$ on turn $t-1$. In a separate call on turn $t$, it reuses $D_t$ as a draft and revises it as needed based on $H_t$ and the new observation $o_t$, which includes the measured state $q_t$. The resulting update $Y_t$ in Eq.~\eqref{eq:action} encodes the~\emph{updated command} $a_t$. Its target $q_t\oplus a_t$ serves as the estimated starting state $\widehat q_{t+1}$ for the next forecast. The VLM can therefore start drafting $D_3$ as soon as it finishes $Y_2$. On turn~4, however, the robot takes $o_4$ before $D_4$ is complete and waits $R_4$ for the remaining tokens. The VLM then uses the stored $o_4$ to generate $Y_4$.

\subsection{Command Correction}
\label{sec:move}

The scene may have changed since the robot acquired $I_{t-1}$, and the measured state $q_t$ may differ from $\widehat q_t$. The forecast command $\lead_t$ may therefore differ from the command $a_t$ that the VLM would generate from the new observation $o_t$. While the robot executes $\lead_t$, the VLM checks the forecast against $o_t$ and revises it as needed. The longer the update takes, the farther the robot may travel toward a misaligned target and the less time the VLM has to forecast the following command. The forecast and the update share the same interaction history $H_t$ (Eqs.~\eqref{eq:action} and~\eqref{eq:forecast}). Even if the new observation changes one field of the command, other fields may still match. We can therefore speed up the update by reusing tokens from $D_t$ even after the first mismatch.

\begin{figure}[t]
  \centering
  \includegraphics[trim=8 8 8 8,width=\linewidth]{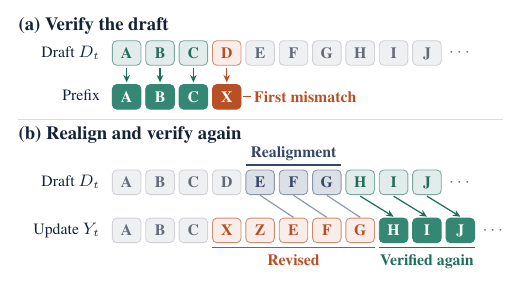}
  \caption{Draft reuse in Command Correction. Each letter denotes a token. Starting at the first mismatch (a), the VLM generates \texttt{XZEFG}. The slanted lines in (b) align the new \texttt{EFG} with the draft. The VLM verifies \texttt{HIJ} again under \texttt{ABCXZEFG}.}
  \label{fig:reuse}
\end{figure}

We use $D_t$ as the draft for speculative decoding~\citep{leviathan,chen}. Given $H_t$ and $o_t$, the VLM verifies a block of proposed tokens in parallel and accepts the longest prefix that exactly matches its greedy predictions. At the first mismatch, the VLM emits its own token. In Figure~\ref{fig:reuse}(a), for example, it accepts \texttt{ABC} and emits \texttt{X} in place of \texttt{D}. Since a revision can change the length of a field, we realign the draft with the update prefix after each mismatch. In Figure~\ref{fig:reuse}(b), the VLM generates \texttt{Z}, \texttt{E}, \texttt{F} and \texttt{G} at the next four mismatches. Only after it emits \texttt{G} does the match on \texttt{EFG} shift the draft one position to the right (Appendix~\ref{app:implementation}, Figure~\ref{fig:realignment}). The decoder then proposes \texttt{HIJ} again. The VLM verifies these candidates under \texttt{ABCXZEFG} without reusing earlier verification results. If the alignment is unreliable, we use suffix proposals~\citep{suffix} and try to realign the draft at the next step.

A token mismatch tells the VLM where to revise the draft. To decide whether to interrupt the forecast command, the action controller compares each completed field of $Y_t$ with its counterpart in the original forecast $D_t$. Each field represents one component of $\Delta p_t$ or $\Delta\phi_t$, or the sign of $g_t$. For field $j$, let $v_{t,j}$ and $\widehat v_{t,j}$ denote its updated and forecast values, respectively, and $\epsilon_j$ its tolerance. The first discrepancy beyond tolerance triggers a brake signal at time:
\begin{equation}
  \tau_t=\min\{u_{t,j}: |v_{t,j}-\widehat v_{t,j}|>\epsilon_j\},
  \label{eq:signal}
\end{equation}
where $u_{t,j}$ is the elapsed time from the update request to the completion of field $j$. For the gripper, $\epsilon_j=0$ and $g_t=0$ specifies no change. If all fields are within tolerance, we set $\tau_t=\infty$. A signal from Eq.~\eqref{eq:signal} triggers early braking only if the robot is still moving and the update is incomplete at the next control step. The controller then stops executing $\lead_t$ and brakes by holding the current EEF pose.

As soon as the VLM completes the update $Y_t$, it can start forecasting $D_{t+1}$. At the next control step, the controller begins tracking $q_t\oplus a_t$ and applies $g_t$. We call this switch to the updated command the~\emph{handoff}. Computing the target from $q_t$, the state measured at observation time, avoids repeating the displacement already covered while executing $\lead_t$ and braking. The controller withholds gripper changes throughout both phases. On turn 2 in Figure~\ref{fig:framework}, $D_2$ and $Y_2$ are an~\emph{exact match}, so $\lead_2=a_2$. On turn 3, some tokens differ, but all fields remain~\emph{within tolerance}, allowing the controller to redirect the robot at handoff without braking. On turns 4 and 5, a field falls~\emph{outside tolerance} while the VLM is still decoding. In both cases the controller stops executing $\lead_t$ and starts braking at the next control step. On turn 5, the robot comes to rest and then waits $W_5$ for the VLM to finish generating $Y_5$.

\subsection{Motion Blending}
\label{sec:blending}

Even without waiting for the VLM, the robot may stop at each intermediate target (Figure~\ref{fig:teaser}(b)). A trajectory planner can round a corner near a waypoint when it knows both adjoining segments~\citep{kunz2012time}. In our setting, the second segment comes from $a_{t+1}$, which depends on the next observation, so we use the forecast command $\lead_{t+1}$ in its place.

\begin{figure}[t]
  \centering
  \includegraphics[trim=8 8 8 8,width=\linewidth]{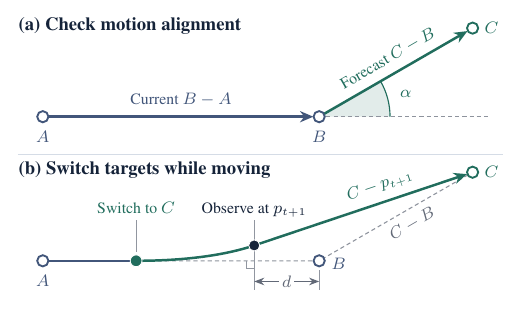}
  \caption{Motion Blending. (a) We measure the turn angle $\alpha$ from the forward extension of $AB$. (b) The controller switches to $C$ before the EEF reaches $B$. The robot then takes $o_{t+1}$ at $p_{t+1}$, and $C-p_{t+1}$ replaces $C-B$ to preserve the target $C$.}
  \label{fig:blend}
\end{figure}

We blend the current motion with the forecast one only when the two are nearly aligned. In Figure~\ref{fig:blend}(a), the EEF moves from its position $A$ in $q_t$ toward the target $B$ of $a_t$. Applying $\lead_{t+1}$ at $B$ gives the forecast target $C$. We require both $B-A$ and $C-B$ to have length at least $L_{\min}$ and their turn angle $\alpha$ to be at most $\alpha_{\max}$. We measure $\alpha$ in 3D to include ascending and descending motions. Neither command may change the gripper state or rotate the EEF by more than $\phi_{\max}$ per component. Earlier braking on turn $t$ does not preclude blending.

Figure~\ref{fig:blend}(b) shows the transition for two commands that pass these tests. Once $\lead_{t+1}$ is available, the controller checks the EEF pose and velocity near $B$, the turn angle and the room to brake. If these checks pass, it switches the position target to $C$ and retains the orientation target of $a_t$. The robot takes $o_{t+1}$ on the same or a later control step, near a plane perpendicular to $AB$ at a nominal distance $d$ before $B$. This observation marks the \emph{early transition} to turn $t+1$. In this example, the EEF is already moving toward $C$ when the robot starts executing $\lead_{t+1}$ at $p_{t+1}$, just short of $B$. To preserve the target $C$, the controller uses $C-p_{t+1}$ in place of $C-B$ and adjusts rotation similarly. The VLM still verifies $D_{t+1}$, and Eq.~\eqref{eq:signal} uses the original forecast fields (Appendix~\ref{app:pass}). We set $L_{\min}=2$\,cm, $\alpha_{\max}=60^\circ$, $\phi_{\max}=0.10$\,rad and $d=1$\,cm throughout our experiments.

\subsection{Timing Analysis}
\label{sec:time}

The robot can wait for two different outputs from the VLM. Let $R_t$ denote the time the robot spends waiting for the forecast tokens $D_t$ after taking $o_t$. Let $W_t$ denote the time it spends idle while the VLM generates the update $Y_t$ from $o_t$. Time under $\lead_t$ and time spent braking both count as execution.

On turn 4 in Figure~\ref{fig:framework}, the robot waits for $D_4$ ($R_4>0$) but switches to $a_4$ during braking ($W_4=0$). On turn 5, $D_5$ is ready at $o_5$ ($R_5=0$), but the robot stops before $Y_5$ is ready ($W_5>0$).

A transition is free of idle time when $R_t=W_t=0$. Since the EEF may still move slightly while the robot waits for inference, we assess rest separately using its linear and angular speeds (Appendix~\ref{app:implementation}). Let $E_t$ count the control steps spent executing $\lead_t$, braking or executing $a_t$ on turn $t$, and let $\tick$ denote the control period. Summing over all turns, including the first, we obtain the episode time $T$ as:
\begin{equation}
  T=\underbrace{\sum_t(R_t+W_t)}_{\text{idle time}}
   +\underbrace{\tick\sum_t E_t}_{\text{execution time}} .
  \label{eq:time}
\end{equation}
Command Correction can shorten $W_t$ by speeding up the update. Finishing $Y_t$ sooner also gives the VLM more time to generate $D_{t+1}$, which can reduce $R_{t+1}$. Motion Blending can further reduce $E_t$ by avoiding unnecessary deceleration and reacceleration. Appendix~\ref{app:protocol} derives the two idle time terms, and Algorithm~\ref{alg:stream} summarizes~\method{}.
\section{Experiments}
\label{sec:experiments}
\begin{table*}[t]
\centering
\caption{Results with SPAR~\citep{spar}. Episode times are averaged over all trials (All), trials solved under each schedule (Own) and trials solved under both (Joint). Both speedups use all trials. Bold marks the best results per benchmark.}
\label{tab:main}
\small
\setlength{\tabcolsep}{3.45pt}
\renewcommand{\arraystretch}{1.14}
\begin{tabular}{ll*{11}{r}}
\toprule
& & \multicolumn{5}{c}{Success rate (\%)} & \multicolumn{3}{c}{Mean episode time (s)} & Mean turn & \multicolumn{2}{c}{Speedup}\\
\cmidrule(lr){3-7}\cmidrule(lr){8-10}\cmidrule(lr){12-13}
Benchmark & Schedule & Spatial & Object & Goal & Long & Overall & All & Own & Joint & time (ms) & Episode & Turn\\
\midrule
LIBERO & Synchronous & \textbf{100.00} & \textbf{100.00} & \textbf{100.00} & 97.80 & \textbf{99.45} & 11.47 & 11.34 & 11.30 & 527.31 & 1.00\texttimes{} & 1.00\texttimes{}\\
\rowcolor{asyncRow}
\cellcolor{white}\citep{libero} & Asynchronous & 99.80 & \textbf{100.00} & 99.40 & \textbf{98.00} & 99.30 & \textbf{7.92} & \textbf{7.78} & \textbf{7.75} & \textbf{353.48} & \textbf{1.45\texttimes{}} & \textbf{1.49\texttimes{}}\\
\midrule
LIBERO-Plus & Synchronous & \textbf{93.55} & 95.08 & 85.06 & 87.22 & 90.15 & 12.91 & 11.54 & 11.44 & 492.70 & 1.00\texttimes{} & 1.00\texttimes{}\\
\rowcolor{asyncRow}
\cellcolor{white}\citep{plus} & Asynchronous & 93.05 & \textbf{95.12} & \textbf{85.91} & \textbf{88.17} & \textbf{90.50} & \textbf{9.51} & \textbf{8.02} & \textbf{7.87} & \textbf{345.10} & \textbf{1.36\texttimes{}} & \textbf{1.43\texttimes{}}\\
\midrule
LIBERO-PRO & Synchronous & 85.15 & 91.40 & 68.70 & \textbf{66.15} & 77.85 & 14.86 & 11.57 & 11.30 & 463.46 & 1.00\texttimes{} & 1.00\texttimes{}\\
\rowcolor{asyncRow}
\cellcolor{white}\citep{pro} & Asynchronous & \textbf{86.90} & \textbf{91.90} & \textbf{72.80} & 66.00 & \textbf{79.40} & \textbf{11.59} & \textbf{8.06} & \textbf{7.78} & \textbf{341.35} & \textbf{1.28\texttimes{}} & \textbf{1.36\texttimes{}}\\
\bottomrule
\end{tabular}\space{}
\end{table*}

In this section, we test whether~\mbox{\method{}} can reduce mean episode time without compromising task success. After describing the experimental setup (Section~\ref{sec:setup}), we compare the synchronous and asynchronous schedules on three LIBERO benchmarks (Section~\ref{sec:mainresults}). Section~\ref{sec:analysis} examines whether the robot moves more continuously and smoothly, how reliable the forecasts are and when correction helps.

\subsection{Experimental Setup}
\label{sec:setup}

\noindent\textbf{Benchmarks and implementation.}
We evaluate both synchronous and asynchronous schedules on LIBERO~\citep{libero}, LIBERO-Plus~\citep{plus} and \mbox{LIBERO-PRO}~\citep{pro}. For each task, the two runs in a pair start from the same initial state (Appendix~\ref{app:paired}).
Both schedules use the Fast variant of SPAR~\citep{spar} (\mbox{SPAR-9B-RL-LIBERO-Fast}, hereafter SPAR), which omits explicit reasoning. Following the official settings, we keep SPAR frozen and use greedy decoding. Inference runs in vLLM~\citep{vllm} with one NVIDIA~H100 GPU per engine. We simulate the robot in \mbox{MuJoCo}~\citep{mujoco} with robosuite~\citep{robosuite}.
The 20\,Hz controller reads the current EEF pose and gripper width at each step. While the robot waits for the VLM, the controller maintains the last setpoint and the simulator normally keeps running to approximate real-world conditions as closely as possible. For both schedules, we allow up to 100 turns per trial and apply the same suite-specific budget to the sum of idle and execution steps (Appendix~\ref{app:protocol}).

\noindent\textbf{Evaluation metrics.}
Success rate is the percentage of trials in which the robot completes the task within the budget. Episode time is the sum of idle and execution time from the first observation until the trial ends (Eq.~\eqref{eq:time}). It includes the initial wait but excludes rendering and communication delays. If the robot completes the task or reaches the step limit mid-turn, timing stops at that step.
Mean turn time is the total episode time across successful and failed trials divided by the total number of turns. For each time metric, speedup is the ratio of synchronous to asynchronous mean time over all trials.
We assess motion continuity by measuring how often the robot moves from one command to the next without waiting. For smoothness, we compare the absolute change in EEF speed over equal periods of forecast command execution (Section~\ref{sec:analysis}).

\subsection{Task Success and Episode Time}
\label{sec:mainresults}
\begin{figure}[!t]
\centering
\includegraphics[trim=8 8 8 8,width=\linewidth]{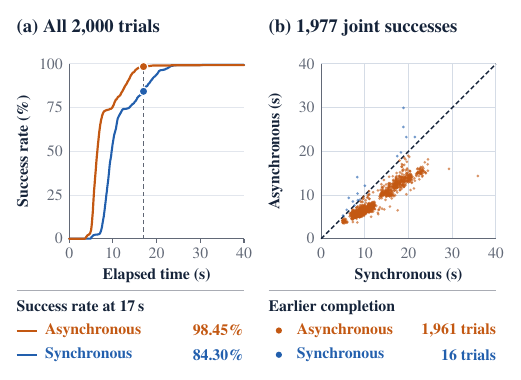}
\caption{Task completion on LIBERO~\citep{libero}. The dashed lines mark 17\,s in (a) and equal completion times in (b). Points below the diagonal favor the asynchronous schedule.}
\label{fig:bytask}
\end{figure}

Table~\ref{tab:main} reports success rates for each suite and for each benchmark as a whole (\emph{Overall}).

\begin{samepage}
The two schedules achieve comparable success rates on all three benchmarks, with the largest gain from asynchronous execution on the Goal suite of \mbox{LIBERO-PRO}~\citep{pro}.
In Table~\ref{tab:main}, asynchronous execution reduces mean turn time and consistently shortens episodes (also seen in Figure~\ref{fig:teaser}(c)).\par
\end{samepage}

Because the two schedules can succeed on different trials, we report mean episode time over all trials (\emph{All}), those solved under each schedule (\emph{Own}) and those solved under both (\emph{Joint}). The speedup persists when we restrict the comparison to the same successful trials.
Table~\ref{tab:breakdown} shows how changes in idle time and execution time contribute to the overall speedup on each benchmark.

Figure~\ref{fig:bytask}(a) shows that both schedules eventually solve nearly all trials on LIBERO~\citep{libero}. However, under the same tight time budget, \mbox{\method{}} achieves a substantially higher success rate than the \mbox{synchronous baseline}. Each point in Figure~\ref{fig:bytask}(b) represents a trial solved under both schedules. Nearly all points fall below the diagonal, indicating earlier completion from the same initial state under the asynchronous schedule (Appendix~\ref{app:deadline}).
\begin{table}[t]
\centering
\caption{Idle time on LIBERO~\citep{libero} after the first turn. Averages include transitions and episodes with no idle time.}
\label{tab:transitions}
\small
\setlength{\tabcolsep}{2.4pt}
\begin{tabularx}{\linewidth}{@{}Xrr@{}}
\toprule
Metric & \llap{Synchronous} & Asynchronous\\
\midrule
Transitions & 41,519 & 42,814\\
Immediate starts & 0.00\% & \textbf{85.26\%}\\
Transitions with no idle time & 0.00\% & \textbf{83.72\%}\\
Idle time per transition & 170.54\,ms & \textbf{7.99\,ms}\\
\midrule
Transitions with idle time per episode & 20.76 & \textbf{3.49}\\
Idle time per episode & 3.540\,s & \textbf{0.171\,s}\\
\bottomrule
\end{tabularx}
\end{table}
\subsection{Analysis}
\label{sec:analysis}

\noindent\textbf{Does~\method{} improve motion continuity?}
Table~\ref{tab:transitions} compares how often the robot can execute a forecast command without an initial wait and how often it avoids waiting throughout the turn ($R_t=W_t=0$). Both rates cover all LIBERO~\citep{libero} transitions, one per turn after the first. Under the synchronous schedule, the robot waits at every transition. With~\method{}, it can execute $\lead_t$ without an initial wait if Speculative Forecasting finishes by the start of turn~$t$. On turn~4 in Figure~\ref{fig:framework}, the robot waits for the remaining forecast tokens. On turn~5, it starts immediately but brakes to a stop and waits for the update. Most asynchronous transitions start immediately, and nearly as many require no wait at all.

To see whether the robot also reaches its target sooner, we time the motion from $o_2$ until the EEF reaches the target. Since paths can differ across schedules, we match trials by starting state, updated command and target on turn~2 (Appendix~\ref{app:first}). In every pair, the asynchronous run incurs no idle time on this turn. Faster command generation explains only part of the average time saved. By executing the forecast command, the robot can advance toward the target while the VLM checks the forecast against the new observation and revises it as needed.

\begin{table}[t]
\centering
\caption{Motion Blending on LIBERO~\citep{libero}.}
\label{tab:speeds}
\small
\renewcommand{\arraystretch}{1.22}
\setlength{\tabcolsep}{2.35pt}
\begin{tabularx}{\linewidth}{@{}Xrrr@{}}
\toprule
\multicolumn{4}{@{}l}{\textbf{(a) EEF speed at $o_2$} (1,695 trials)}\\
Schedule & \llap{$<0.03$\,m/s} & $[0.03,0.20)$\,m/s & $\geq 0.20$\,m/s\\
\midrule
Synchronous & 1,695 & 0 & 0\\
Asynchronous w/o blending & 1,695 & 0 & 0\\
\rowcolor{asyncRow}
Asynchronous & 20 & 140 & 1,535\\
\end{tabularx}\par
\setlength{\tabcolsep}{3pt}
\begin{tabularx}{\linewidth}{>{\centering\arraybackslash}X>{\centering\arraybackslash}Xc}
\midrule
\multicolumn{3}{@{}l}{\textbf{(b) Absolute change in EEF speed} (1,496 pairs)}\\
\rule{0pt}{2.2em}\shortstack{Median\\w/o blending} & \shortstack{Median\\w/ blending} & \shortstack{Pairs with a smaller\\change w/ blending}\\
\midrule
$\geq 0.236$\,m/s & $\leq 0.045$\,m/s & 97.39\%\\
\bottomrule
\end{tabularx}
\end{table}
\noindent\textbf{Does~\method{} improve motion smoothness?}
Even without waiting for the VLM, the robot may slow down and accelerate again between nearly aligned motions. Under the synchronous baseline in Figure~\ref{fig:teaser}(b), the EEF slows before each wait. Since task success alone cannot reveal this slowdown~\citep{chunkjerk}, we compare EEF speed at $o_2$ across three settings in Table~\ref{tab:speeds}(a). For each eligible first transition on LIBERO (Section~\ref{sec:blending}), all three runs share the initial state and $a_1$, and the two asynchronous runs share $\lead_2$. At $o_2$, the EEF is nearly at rest under both schedules without Motion Blending, but usually still moving with it.

To isolate the effect of blending, Table~\ref{tab:speeds}(b) pairs asynchronous runs with no idle time on turn~2 and equal numbers of steps under $\lead_2$. We measure the absolute change in EEF speed from $o_2$ to the end of forecast command execution, before any braking. When the EEF settles at the first target, the stopping threshold bounds its speed at $o_2$ (Appendix~\ref{app:early}). In nearly all pairs, the upper bound on the change with blending falls below the lower bound without it. Blending thus smooths the transition even when neither run involves a wait. The last two columns of Table~\ref{tab:responses} (Appendix~\ref{app:paired}) compare all LIBERO trials with early braking enabled in both settings. Blending reduces the mean number of execution steps and mean episode time, with little change in idle time and no change in success rate.

\noindent\textbf{How reliable are the forecasts, and when does correction help?}
The robot acts on the forecast before it knows the updated target. Table~\ref{tab:forecast}(a) compares Speculative Forecasting with repeating the previous EEF translation. We evaluate both offline on the same synchronous LIBERO trajectories from Section~\ref{sec:mainresults}, measuring Euclidean error against the translation the VLM generates from the next observation. Speculative Forecasting yields a smaller error in most transitions. Table~\ref{tab:forecast}(b) measures progress from $o_t$ to handoff, when the controller starts applying $a_t$. In a majority of all asynchronous transitions, the EEF moves more than 3\,mm closer to the updated target without waiting.

\begin{table}[!t]
\centering
\caption{Forecast accuracy and motion during correction on LIBERO~\citep{libero}. We evaluate (a) offline on trajectories from synchronous runs and (b,c) during asynchronous execution.}
\label{tab:forecast}
\small
\setlength{\tabcolsep}{3pt}
\renewcommand{\arraystretch}{1.08}
\begin{tabularx}{\linewidth}{Xrrr}
\toprule
\multicolumn{4}{@{}l}{\textbf{(a) Translation forecast error} (41,519 transitions)}\\
\rowcolor{tableHeader}
Forecasting method & Mean & Median & Lower error\\
Repeat last translation & 2.78\,cm & 2.80\,cm & 5.1\%\\
Speculative Forecasting & \textbf{0.99\,cm} & \textbf{0.58\,cm} & \textbf{93.9\%}\\
\midrule
\multicolumn{4}{@{}l}{\textbf{(b) Progress at handoff without waiting} (42,814 transitions)}\\
\rowcolor{tableHeader}
Distance to updated target & \multicolumn{2}{r}{Transitions} & Share\\
Any decrease & \multicolumn{2}{r}{33,650} & 78.6\%\\
Decrease $>3$\,mm & \multicolumn{2}{r}{31,414} & 73.4\%\\
\midrule
\multicolumn{4}{@{}l}{\textbf{(c) During forecast command execution} (42,811 turns)}\\
\rowcolor{tableHeader}
Forecast vs.\ update & \multicolumn{2}{r}{Turns} & Share\\
Exact token match & \multicolumn{2}{r}{2,484} & 5.80\%\\
Revision within tolerance & \multicolumn{2}{r}{27,971} & 65.34\%\\
Revision outside tolerance & \multicolumn{2}{r}{12,356} & 28.86\%\\
\bottomrule
\end{tabularx}
\end{table}
Even then, the forecast endpoint can lie farther from the updated target than the EEF at handoff (Appendix~\ref{app:handoffs}). Command Correction lets the robot change course at handoff to preserve that progress. For turns in which the robot executes $\lead_t$, Table~\ref{tab:forecast}(c) compares $D_t$ with $Y_t$. Exact token matches are rare, but most revisions stay within field tolerances and require no braking (Figure~\ref{fig:framework}, turn~3). A completed field outside tolerance triggers a brake signal. Table~\ref{tab:joint}(b) shows that most signals lead to braking and a handoff before the robot stops, as on turn~4 in Figure~\ref{fig:framework} and in the recorded trial in Figure~\ref{fig:brake}(a). Few lead to a wait after stopping (Figure~\ref{fig:framework}, turn~5). The first two settings in Table~\ref{tab:responses} isolate early braking with blending disabled. Here we count all handoffs, including those preceded by a wait. Early braking reduces the share of handoffs at which the EEF is more than 3\,mm farther from the updated target than at $o_t$, with little effect on mean episode time.
\section{Conclusion}
\label{sec:conclusion}

We presented~\method{}, a framework for asynchronous control in native RUAs. Speculative Forecasting predicts the next command during the current motion. The robot can execute the forecast command while Command Correction revises it as needed using the new observation. For nearly aligned motions, Motion Blending uses the same forecast to switch targets before the EEF comes to rest. Experiments on LIBERO, LIBERO-Plus, and LIBERO-PRO show that~\mbox{\method{}} reduces mean episode time while maintaining comparable success rates. The robot pauses less often and moves more smoothly from one action to the next.

\paragraph{Limitations.}
Command Correction can quickly revise a misaligned forecast, but at high speeds the EEF may make unintended contact before the controller can brake or redirect it. The base VLM must also keep pace with the robot~\citep{lagbench}. If forecasts routinely arrive after the current motion ends, the robot may still spend considerable time waiting.
\section*{AI Use Statement}
OpenAI Codex assisted with literature search, writing, figures, analysis code and log verification. The authors take responsibility for the paper.

\section*{Impact Statement}
This work aims to make native robot-use agents more responsive. By reducing pauses between motions,~\method{} helps robots complete tasks sooner. For people who rely on robots to fetch everyday items, this could mean a shorter wait for assistance. Because a robot may act on a misaligned forecast, using it near people would require safeguards against unintended contact.

\newpage
\appendix
\onecolumn
\section{Implementation Details}
\label{app:implementation}

\paragraph{Prompts and interaction history.}
Both schedules use the prompt format of SPAR~\citep{spar}. At the start of each episode, the system message specifies the observation and action formats, the execution protocol, the camera setup and the task instruction. It describes a fixed external camera and a wrist camera, gives the image directions corresponding to the robot's base axes, and states that observations continue until the task ends. It asks for a single JSON object specifying a relative change for each quantity, with zero indicating no change. The VLM writes each value as a decimal number in plain text, so a field spans several tokens, whereas autoregressive VLAs emit discrete action tokens~\citep{rt2,openvla,fast}. We retain SPAR's description of ordinary execution, in which the robot settles before the next observation. The controller implements early transitions without changing this prompt.

At each observation $o_t$, we read the EEF position, roll, pitch, yaw and gripper width directly from the simulator. The user message contains this state $q_t$ as JSON, followed by a reminder of the output format and labeled images from the external and wrist cameras. Positions and widths are rounded to 0.1\,cm and angles to 0.01\,rad. In Fast mode, we prefill an empty reasoning block and the JSON header up to the first coordinate, leaving the VLM to generate the values. The interaction history retains the system message and all preceding observation--response pairs, including their images, throughout the episode. To forecast $D_{t+1}$, we temporarily append a user message with the estimated robot state $\widehat q_{t+1}$ and the images $I_t$ to $H_{t+1}$. Neither this message nor its reply enters the history. The next update uses the actual observation $o_{t+1}$ with the same $H_{t+1}$.

\paragraph{Forecasting and draft verification.}
Both schedules use suffix decoding~\citep{suffix}, a form of speculative decoding~\citep{blockwise,leviathan,chen,draftverify,specsurvey} that retrieves draft tokens from existing text instead of running a draft model~\citep{llma,pld,rest}. We disable the suffix cache shared across requests so that a forecast can supply draft tokens to the next update only when we explicitly pass $D_t$ to the decoder. For Table~\ref{tab:forecast}(a), we evaluate forecasts offline on trajectories from synchronous runs. These forecasts do not affect execution or subsequent decoding, and their latency does not count toward episode time.

\suppressfloats[t]
\begin{algorithm}[t]
\caption{\method{} with one EEF command per inference}
\label{alg:stream}
\begin{algorithmic}[1]
\REQUIRE Frozen VLM $\pi_\theta$, initial context $H_1$, control period $\tick$, turn limit $K$
\STATE Set $D_1=\varnothing$, $R_1=0$ and $e_1=\mathrm{false}$. Stop on success or budget exhaustion at any step.
\FOR{$t=1,\ldots,K$}
  \STATE Observe $o_t=(I_t,q_t)$. Set $q_t^{\mathrm{ref}}\leftarrow\widehat q_t$ if the preceding turn ended early ($e_t$), and $q_t^{\mathrm{ref}}\leftarrow q_t$ otherwise.
  \STATE For $t>1$, wait for any remaining tokens of $D_t$. Count this wait after taking $o_t$ as $R_t$.
  \STATE Queue the update $Y_t=\pi_\theta(H_t,I_t,q_t)$ using $D_t$ as a draft when available.
  \IF{$D_t$ parses into a valid forecast command $\lead_t$ and the update meets the timing limit in Appendix~\ref{app:protocol}}
    \STATE Start executing $\lead_t$ by tracking $q_t^{\mathrm{ref}}\oplus\lead_t$. Withhold gripper changes until handoff.
    \STATE Compare each completed field of $Y_t$ with the corresponding field in the original forecast (Eq.~\eqref{eq:signal}).
    \IF{a brake signal arrives and, at the next step, the robot is moving and the update is incomplete}
      \STATE Maintain the current EEF pose until rest or update completion. Continue decoding $Y_t$.
    \ENDIF
    \STATE If the robot stops before $Y_t$ is complete, hold the last setpoint for the remaining time $W_t$ (Eq.~\eqref{eq:wait}).
  \ELSE
    \STATE Count the entire time spent generating $Y_t$ as idle time $W_t$.
  \ENDIF
  \STATE On the last token, parse $Y_t$ into the updated command $a_t$ or stop on failure. Append $(o_t,Y_t)$ to $H_t$ to form $H_{t+1}$.
  \IF{$t<K$}
    \STATE Start forecasting $D_{t+1}=\pi_\theta(H_{t+1},I_t,\widehat q_{t+1})$ with $\widehat q_{t+1}=q_t\oplus a_t$.
  \ENDIF
  \STATE At the next control step, execute $a_t$ by tracking $q_t\oplus a_t$ and applying $g_t$. Set $e_{t+1}$ to false.
  \STATE After each step under $a_t$, check for ordinary completion. Otherwise, if the update met the timing limit and $\lead_{t+1}$ is eligible and ready, switch from $B$ to $C$ when the approach tests pass.
  \STATE On or after the switch, end the turn with $e_{t+1}$ true when the observation criterion holds. Restore $B$ if the test times out (Appendix~\ref{app:pass}).
  \STATE If another turn follows, compute $R_{t+1}$ by Eq.~\eqref{eq:residual}.
\ENDFOR
\end{algorithmic}
\end{algorithm}

\noindent\begin{minipage}[t]{.405\linewidth}
\vspace{0pt}\setlength{\parskip}{6pt}
In Algorithm~\ref{alg:stream}, the VLM uses the same images $I_t$ to generate the update $Y_t$ from the measured robot state $q_t$ and to forecast $D_{t+1}$ from the estimated robot state $\widehat q_{t+1}=q_t\oplus a_t$. Passing the same image identifiers lets the VLM reuse the visual features across the two calls. The forecast uses the estimated EEF pose in the robot base frame, with angles wrapped to $(-\pi,\pi]$. We set the gripper width to its fully open or closed value for an opening or closing command, respectively, and retain the measured width for $g_t=0$.

We omit the turn index and align the update prefix $Y_{1:n}$ with each draft position $1\le j<|D|$. For $n>0$, the number of matches over the last $w_j=\min(6,n,j)$ tokens is
\begin{equation}
  s(j)=\sum_{i=0}^{w_j-1}\mathbf{1}\{Y_{n-i}=D_{j-i}\}.
  \label{eq:align}
\end{equation}
We maximize $s(j)$, breaking ties by proximity to $n$ and then by the larger $j$. If $s(j)\geq\min(2,n)$, we propose up to 24 tokens starting at $D_{j+1}$. Otherwise, we use suffix proposals.

In Figure~\ref{fig:realignment}, $j=7$ (\texttt{BC}) wins the tie with $j=6$ (\texttt{EF}) at $n=7$. At $n=8$, $j=7$ matches \texttt{EFG} and $j=8$ matches only \texttt{C}, so the decoder proposes \texttt{HIJ} one position later.
\end{minipage}\hfill
\begin{minipage}[t]{96.5mm}
\vspace{0pt}\centering
\captionsetup{type=figure}
\includegraphics[trim=8 8 8 8,width=\linewidth]{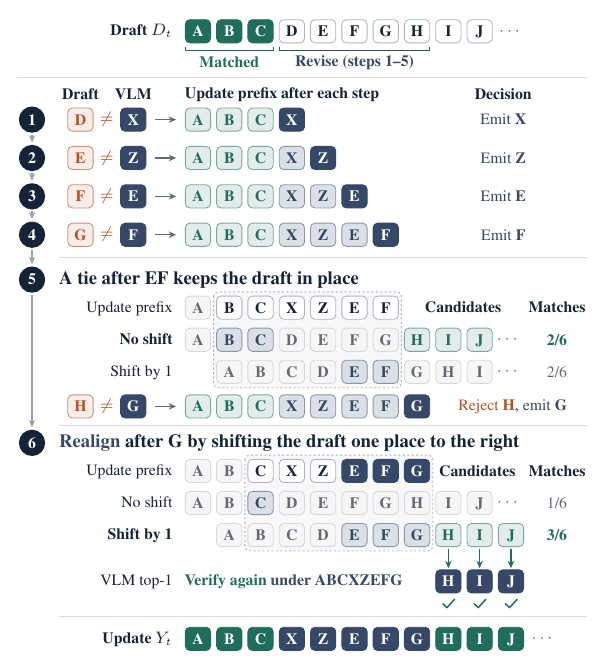}
\caption{Draft realignment in the example from Figure~\ref{fig:reuse}. We score every valid position using Eq.~\eqref{eq:align} and show only $j=n$ and $j=n-1$.}
\label{fig:realignment}
\end{minipage}

\paragraph{Controller thresholds.}
A comma or closing brace completes a field for Eq.~\eqref{eq:signal}. The controller compares the values in binary floating point, with a tolerance $\epsilon_j$ of 1\,cm for each translation component and 0.05\,rad for each rotation component. For the gripper, it compares the signs of the two commands. The controller sends zero on the gripper channel while executing $\lead_t$ and during braking. It declares the updated target~\emph{reached} when the position and orientation errors are below 3\,mm and 0.02\,rad, respectively, the gripper passes its completion test and the EEF is at rest. Rest requires both a linear speed below 0.03\,m/s and an angular speed below 0.15\,rad/s.

Figure~\ref{fig:framework} aligns each brake signal and update completion with the corresponding controller response for clarity. In simulation, we first run the VLM calls for a turn. The engine timestamps indicate when each field is complete and when the update is ready. We then advance the simulator. The controller can act on each event at the first 50\,ms control boundary at or after its timestamp (Figure~\ref{fig:brake}). This is possible because both calls use images captured before either request. We determine the control steps before rounding the recorded times to 0.01\,ms.

\subsection{Motion Blending at Control Boundaries}
\label{app:pass}

\paragraph{Switching the position target.}
Once $a_t$ and $\lead_{t+1}$ pass the command tests in Section~\ref{sec:blending}, the controller must decide when to redirect the robot from $B$ to $C$. Trajectory planners make a similar choice when they blend two path segments near a via point~\citep{siciliano2009robotics,kunz2012time}. As the robot approaches $B$, the controller checks the EEF position $p$, orientation and linear velocity $v$ at 20\,Hz. Let $A$ be the EEF position in $q_t$, $L=\|B-A\|>0.001$\,m and $u=(B-A)/L$. The signed distance to the plane through $B$ perpendicular to $u$ is $r=L-(p-A)^\top u$, and the speed of approach is $c=\max(0,v^\top u)$. Let $\alpha$ denote the turn angle in Figure~\ref{fig:blend}(a).

After each step under $a_t$, the controller first checks for ordinary completion. It skips the blending tests while stopping, during a stall or until the next forecast command $\lead_{t+1}$ is available. As in Appendix~\ref{app:protocol}, let $M_t$ and $N_t$ denote the times to generate $Y_t$ and $D_{t+1}$, respectively. Let $h_t$ and $b_t$ count the steps spent executing $\lead_t$ and braking, respectively. Execution of $a_t$ starts once both $Y_t$ and the $h_t+b_t$ steps are complete. Thus, after $n$ steps under $a_t$, $D_{t+1}$ is complete if $\max(M_t,(h_t+b_t)\tick)+n\tick\ge M_t+N_t$. The controller then switches the position target to $C$ if the orientation error is below $0.02$\,rad and the following inequalities hold, with distances in meters and times in seconds:
\[
 r\le\min(0.04,\ 0.015+(0.04+\tick/2)c,\ 0.0075/\sin(\alpha/2)),
 \qquad \|C-p\|\ge 0.015+0.04\|v\|.
\]
The first inequality limits the remaining distance to $B$ at which the controller can switch targets. A sharper turn tightens this limit through the last term, which we omit for $\alpha\le10^{-6}$\,rad. The second inequality ensures that the EEF has room to slow down as it approaches $C$.

\paragraph{Taking the next observation.}
The robot can start moving toward $C$ before it takes $o_{t+1}$. Beginning with the step on which it switches targets, the controller checks when to take the observation. It ends the turn at the first eligible control boundary satisfying $r\le\min(d,L/2)+c\tick/2$, where $d=0.01$\,m is the nominal offset in Figure~\ref{fig:blend}(b). The half-step term accounts for the distance the EEF travels between control steps. There is no minimum speed requirement. If this test still fails at an eligible check six or more control steps after the switch, the controller restores $B$ and disables blending for this turn. After an early transition, the controller adds the difference between the EEF poses in $\widehat q_{t+1}$ and $q_{t+1}$ to the forecast pose increment, wrapping each angle difference to the shortest arc. This adjustment preserves the target of the forecast command. The controller still compares the updated fields with the original forecast in Eq.~\eqref{eq:signal}.

\subsection{Idle Time and Step Budgets}
\label{app:protocol}

\paragraph{Waiting for the update.}
We derive the two idle time terms in Eq.~\eqref{eq:time} for turns that run to completion. In~\method{}, the request for $Y_t$ follows the observation $o_t$ and any wait $R_t$ for $D_t$. Let $M_t$ denote the time from the update request to the last token of $Y_t$, including visual encoding and prefill. With control period $\tick$, the update spans $k_t$ control steps. For a valid forecast, the signal time $\tau_t$ in Eq.~\eqref{eq:signal} limits execution of $\lead_t$ to at most $\ell_t$ steps. Measuring both times from the update request gives:
\begin{equation}
  k_t=\lceil M_t/\tick\rceil,\qquad
  \ell_t=\min\{k_t,\lceil\tau_t/\tick\rceil\}.
  \label{eq:lead}
\end{equation}
This leaves at most $k_t-\ell_t$ steps for braking. When the signal and the complete update first become available at the same step, the controller applies the updated command directly. Let $h_t$ and $b_t$ count the actual steps spent executing $\lead_t$ and braking, respectively. Both count as execution, so the portion of the update that the robot spends waiting is:
\begin{equation}
  W_t=[M_t-(h_t+b_t)\tick]_+,\qquad [z]_+=\max(z,0).
  \label{eq:wait}
\end{equation}
Without a valid forecast, $h_t=b_t=0$ and $W_t=M_t$. This applies to the first turn under the asynchronous schedule and every turn under the synchronous schedule.

\paragraph{Waiting for the next forecast.}
As soon as the VLM completes the update $Y_t$, it starts generating $D_{t+1}$. Let $N_t$ be the time to generate this forecast. Measured from the request for $Y_t$, the VLM finishes $D_{t+1}$ at time $M_t+N_t$, and the robot takes $o_{t+1}$ at time $W_t+\tick E_t$. Here $E_t$ counts all execution steps on turn $t$ (Eq.~\eqref{eq:time}). If the robot takes $o_{t+1}$ first, it waits for the remaining tokens of $D_{t+1}$ before requesting $Y_{t+1}$. This gives:
\begin{equation}
  R_{t+1}=[M_t+N_t-W_t-\tick E_t]_+.
  \label{eq:residual}
\end{equation}
No forecast is pending on the first turn, so $R_1=0$. Under the synchronous schedule, $R_t=0$ on every turn.

\paragraph{Accounting for idle steps.}

As in concurrent control~\citep{concurrent}, the environment normally continues to evolve during inference. While the robot waits, the controller maintains the last setpoint and sends zero on the gripper channel. It uses the initial EEF pose before the first command and the braking target if the robot comes to rest during braking. Since inference can finish between control steps, we carry the rounding error from one idle interval to the next. For idle duration $w$ and residual $\lambda$ (initially zero), we allocate $m=\max(0,\lfloor(w+\lambda)/\tick+1/2\rfloor)$ steps and carry $w+\lambda-m\tick$ forward. The simulator executes only the steps that fit within the budget. A wait counts in full if its last step exhausts the budget. If the budget cuts a recorded wait short or the robot succeeds during it, we count $\min(w,\max(0,j\tick-\lambda))$, where $j$ is the number of idle steps completed in that interval. Equation~\eqref{eq:time} includes the elapsed idle time even when it rounds to zero steps.

For requests longer than two seconds, we count the corresponding idle interval in the episode time but do not advance the simulator during that interval. An update exceeding this limit also disables forecast command execution and blending on that turn.

Across all three benchmarks, we allow 330, 420, 450 and 780 steps for Spatial, Object, Goal and Long, respectively (Section~\ref{sec:setup}). The limits include both idle and execution steps. For each task and initial state, we record one trajectory per schedule.
\section{Token Verification and Motion Control}
\label{app:tokens}

\begin{figure}[ht]
\centering
\includegraphics[trim=8 8 8 8,width=\linewidth]{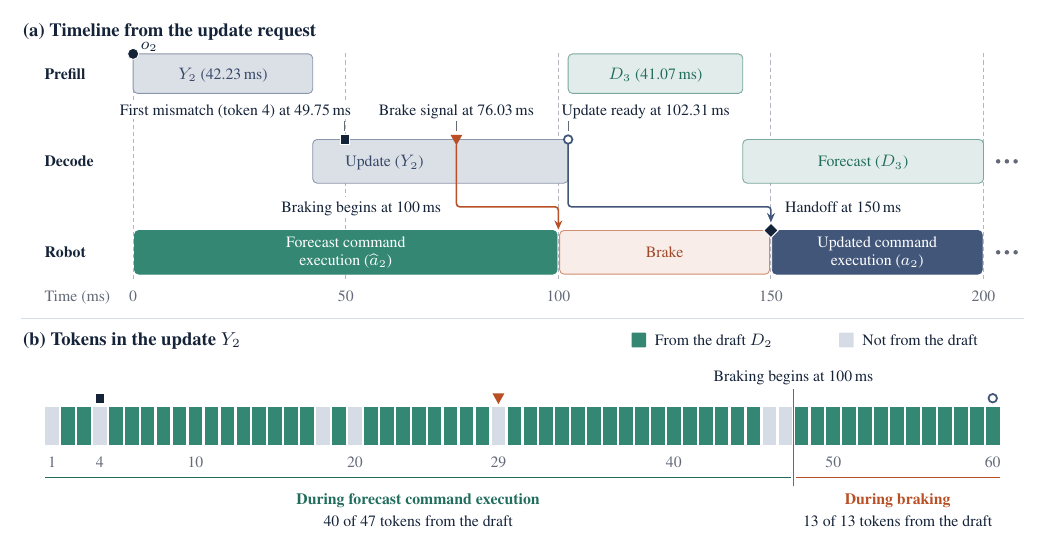}
\caption{Command Correction on LIBERO-Goal~\citep{libero}, task 9, trial 47, turn 2. (a) Prefill runs through the first token and includes visual encoding for the update $Y_2$. The forecast $D_3$ reuses the visual features. Dashed lines mark the 50\,ms control boundaries. (b) Each tile represents one token of the update $Y_2$, in decoding order. Tokens 21--29 arrive together and complete $\Delta z$, triggering the brake signal. The vertical line marks the start of braking after token 47.}
\label{fig:brake}
\end{figure}

Figure~\ref{fig:brake}(a) shows the robot placing a wine bottle on a rack. The forecast $D_2$ is ready at $o_2$, so the robot starts executing $\lead_2$ immediately ($R_2=0$). The fourth token of $Y_2$ differs from the draft, but the completed $\Delta x$ field changes by only 0.1\,cm. The robot keeps moving. The VLM then revises $\Delta z$ from $-2.2$ to $-3.9$\,cm. This change exceeds the 1\,cm tolerance and triggers a brake signal (Eq.~\eqref{eq:signal}). The controller begins braking at the next control step and switches to the updated command $a_2$ before the robot stops ($W_2=0$).

The VLM can still reuse the draft after revising $\Delta z$. In Figure~\ref{fig:brake}(b), all 13 tokens received after braking begins come from $D_2$. Across LIBERO, the draft supplies 84.8\% of the tokens received after braking begins.

\begin{table}[ht]
\centering
\caption{Brake signals and robot responses on LIBERO~\citep{libero}. (a) Each row further narrows the set of 42,811 turns in which the robot starts executing the forecast command. (b) Each of the 12,356 signals has one outcome. Waiting refers to time spent idle after braking ($W_t>0$).}
\label{tab:joint}
\small
\setlength{\tabcolsep}{4pt}
\renewcommand{\arraystretch}{1.08}
\begin{minipage}[t]{.46\linewidth}
\begin{tabularx}{\linewidth}{Xr}
\toprule
\textbf{(a) From revision to handoff} & Turns\\
\midrule
Forecast and update tokens differ & 40,327\\
Brake signal issued & 12,356\\
Signal early enough to brake ($\ell_t<k_t$) & 9,995\\
Robot starts braking & 9,469\\
Handoff after braking & 9,430\\
\bottomrule
\end{tabularx}
\end{minipage}\hfill
\begin{minipage}[t]{.515\linewidth}
\begin{tabularx}{\linewidth}{Xrr}
\toprule
\textbf{(b) Response to a brake signal} & Turns & Share (\%)\\
\midrule
Handoff without braking & 2,605 & 21.08\\
Brake and redirect before stopping & 7,936 & 64.23\\
Stop and resume without waiting & 1,088 & 8.81\\
Stop and wait for the update & 406 & 3.29\\
Episode ends before handoff & 321 & 2.60\\
\bottomrule
\end{tabularx}
\end{minipage}
\end{table}

\paragraph{From a brake signal to a handoff.}
Table~\ref{tab:joint}(a) shows how often a token mismatch leads to braking on LIBERO. A field outside tolerance triggers a signal, but the robot need not brake if the controller can apply the updated command at the next control step. Table~\ref{tab:joint}(b) groups all signals by outcome. When the robot brakes, the controller usually redirects it before it stops. Even if the robot comes to rest, it can resume immediately if $Y_t$ is complete at that control step. Only if decoding continues past this point does the robot wait for the update ($W_t>0$), as on turn~5 in Figure~\ref{fig:framework}.

We measure the delay from the brake signal to the start and end of braking on the same 9,430 turns with at least one braking step followed by a handoff. Relative to the signal at $\tau_t$, braking begins at $h_t\tick-\tau_t$ and ends at $(h_t+b_t)\tick-\tau_t$, where $h_t$ and $b_t$ count steps spent executing $\lead_t$ and braking, respectively (Appendix~\ref{app:protocol}). The median delays are 23.21\,ms and 80.15\,ms, respectively. When $W_t>0$, braking ends before handoff.

\subsection{Progress at Handoff}
\label{app:handoffs}

To measure progress during correction (Section~\ref{sec:analysis}), we use the target of the updated command $a_t$ as a fixed reference. At $o_t$, the vector from the EEF to this target is $\Delta p_t$. By handoff, the EEF has moved by $d_t$, including any displacement during braking or waiting. The decrease in distance is
\begin{equation}
 \gain(\Delta p_t,d_t)=\|\Delta p_t\|_2-\|\Delta p_t-d_t\|_2.
 \label{eq:progress}
\end{equation}

We round both distances to 0.001\,cm before subtracting. The distance decreases if $\gain>0$ and increases if $\gain<0$. The 3\,mm threshold for the change in distance matches the controller's position tolerance (Appendix~\ref{app:implementation}).

Table~\ref{tab:forecast}(b) measures progress without waiting across all 42,814 transitions under the asynchronous schedule on LIBERO~\citep{libero}. The denominator for both rows includes transitions that end before handoff. The first row counts transitions with no idle time and a decrease in distance ($\gain>0$). The second counts the subset in which the distance decreases by more than 3\,mm ($\gain>3$\,mm).

For these 31,414 transitions, we compare the forecast endpoint and the EEF position at handoff relative to the same updated target. We compute the endpoint from the displacement sent to the controller, including any adjustment after an early transition (Appendix~\ref{app:pass}). After rounding both distances to 0.001\,cm, we find that in 4,942 cases the forecast endpoint is more than 3\,mm farther from the updated target than the EEF is at handoff.

In the last two rows of Table~\ref{tab:responses}, we use all handoffs in each asynchronous setting as the denominator, including those preceded by a wait. A handoff requires at least one control step under the forecast command and one under the updated command. We report the percentages of handoffs in which the distance to the updated target decreases ($\gain>0$) or increases by more than 3\,mm ($\gain<-3$\,mm), respectively.
With~\method{}, the distance decreases in 94.6\% of the 42,075 handoffs. When the updated target is more than 2\,cm away at $o_t$, this fraction is 99.3\%, compared with 76.6\% for targets within 2\,cm.\space{}
\section{Paired Timing on LIBERO}
\label{app:timing}

\subsection{Task Completion Time}
\label{app:deadline}

In Figure~\ref{fig:bytask}(a), the robot reaches 80\% success on LIBERO in 10.86\,s under the asynchronous schedule and 15.46\,s under the synchronous schedule. Figure~\ref{fig:bytask}(b) compares completion times for the 1,977 trials solved under both schedules. These trials account for 279 of the 283 additional completions by 17\,s under asynchronous execution.

\subsection{Time to Reach the Same Target}
\label{app:first}

The robot can complete the same task along different paths. To compare how quickly the robot reaches the same target under the two schedules, we start with all LIBERO trial pairs from Section~\ref{sec:mainresults}, including failures. For a pair to qualify, both runs must reach the first target with the same command and the same counts of idle and execution steps on turn 1. We then match the EEF and gripper states at $o_2$, the second command $a_2$ and its target. Both motions must reach this target.

We time each motion from $o_2$ until the EEF reaches the target, including any wait for the forecast. The update latency $M_2$ runs from the request for $Y_2$ to its last token (Appendix~\ref{app:protocol}). Under the asynchronous schedule, the robot starts moving at $o_2$ and incurs no idle time on that turn in all 276 matched pairs. On average, it reaches the target 197\,ms sooner than under the synchronous schedule, while $M_2$ falls by 111\,ms. In the subset where the robot brakes, including the example in Figure~\ref{fig:brake}, it still reaches the target 142\,ms sooner on average.

\subsection{Timing and Speed at the First Transition}
\label{app:early}

Table~\ref{tab:speeds}(a) compares EEF speed at $o_2$ under the synchronous schedule and the asynchronous schedule with and without blending. All three runs start from the same state with the same first command $a_1$. The two asynchronous runs also share the forecast command $\lead_2$. With blending enabled, the controller switches early in 1,675 of the 1,695 trials that pass the command tests in Section~\ref{sec:blending}. In the remaining 20, the EEF settles at the first target. In pairs with no idle time on turn~2 in either asynchronous run, blending saves one to four execution steps before $o_2$ when it enables an early transition.

To compare speed changes over equal intervals in Table~\ref{tab:speeds}(b), we retain only pairs in which both asynchronous runs have no idle time on turn~2 and execute $\lead_2$ for the same nonzero number of steps. We measure $|s_1-s_0|$, where $s_0$ is the EEF speed at $o_2$ and $s_1$ is the speed at the end of forecast command execution, before any braking.

The controller records $s_1$ in both runs, but records $s_0$ only at early transitions. At ordinary arrivals, the stopping criterion gives $0\leq s_0<0.03$\,m/s. We use this range and allow for rounding of each recorded speed by up to $0.00005$\,m/s to bound $|s_1-s_0|$.

We report the median lower bound without blending and the median upper bound with blending. The last column reports how often the upper bound with blending falls below the lower bound without it. This holds in 1,457 of 1,496 pairs. The comparison measures the net change in speed. Measuring jerk or the speed spectrum would require more frequent samples~\citep{smoothness,velocityjerk}.

\paragraph{Measured speed profiles.}
For Figure~\ref{fig:teaser}(b), we replay the commands and waits recorded under both schedules on LIBERO-Object task 0, trial 15. Both replays start from the same state, and we verify the states and transition times against the logs. After the gripper closes, we align the traces at the first crossing of $y=-8.5$\,cm toward the basket in the robot base frame. The plot shows linear EEF speed every 2\,ms for 1\,s without smoothing. The shaded intervals mark the time spent waiting under the synchronous schedule. The EEF begins slowing before each wait, whereas under the asynchronous schedule it maintains speed across these transitions.
\section{Additional Experimental Results}
\label{app:additional}

\subsection{Task Variation, Paired Comparisons and Ablations}
\label{app:paired}

\begin{table}[ht]
\centering
\caption{Trial counts and LIBERO results by suite~\citep{libero,plus,pro}. Italic counts show shared successes. Speedups use unrounded mean episode times over all trials, with the synchronous schedule as the reference.}
\label{tab:suites}
\small
\setlength{\tabcolsep}{9pt}
\renewcommand{\arraystretch}{1.05}
\begin{tabular*}{\linewidth}{@{\extracolsep{\fill}}lrrrrr@{}}
\toprule
\multicolumn{6}{@{}l}{\textbf{(a) Trial counts and episode speedup}}\\
& & \multicolumn{3}{c}{Successful trials} & \\
\cmidrule(lr){3-5}
Benchmark & All trials & Synchronous & Asynchronous & Joint & Speedup\\
\midrule
LIBERO & 2,000 & 1,989 & 1,986 & 1,977 & 1.45\texttimes\\
LIBERO-Plus & 10,030 & 9,042 & 9,077 & 8,819 & 1.36\texttimes\\
LIBERO-PRO & 8,000 & 6,228 & 6,352 & 5,930 & 1.28\texttimes\\
\bottomrule
\end{tabular*}\par\smallskip
\begin{tabularx}{\linewidth}{lXrrrrr}
\toprule
\multicolumn{7}{@{}l}{\textbf{(b) Results by LIBERO suite}}\\
\midrule
& & & \multicolumn{3}{c}{Mean episode time (s)} & \\
\cmidrule(lr){4-6}
Suite & Schedule & Success rate & All trials & Own successes & Joint successes & Speedup\\
\midrule
Spatial & Synchronous & 100.00\% (500/500) & 9.36 & 9.36 & 9.36 & 1.00\texttimes{}\\
\textit{499 joint} & Asynchronous & 99.80\% (499/500) & \textbf{6.18} & 6.16 & 6.16 & \textbf{1.51\texttimes}\\
\midrule
Object & Synchronous & 100.00\% (500/500) & 9.95 & 9.95 & 9.95 & 1.00\texttimes{}\\
\textit{500 joint} & Asynchronous & 100.00\% (500/500) & \textbf{6.46} & 6.46 & 6.46 & \textbf{1.54\texttimes}\\
\midrule
Goal & Synchronous & 100.00\% (500/500) & 8.75 & 8.75 & 8.74 & 1.00\texttimes{}\\
\textit{497 joint} & Asynchronous & 99.40\% (497/500) & \textbf{6.14} & 6.05 & 6.05 & \textbf{1.42\texttimes}\\
\midrule
Long & Synchronous & 97.80\% (489/500) & 17.84 & 17.42 & 17.36 & 1.00\texttimes{}\\
\textit{481 joint} & Asynchronous & 98.00\% (490/500) & \textbf{12.90} & 12.52 & 12.51 & \textbf{1.38\texttimes}\\
\bottomrule
\end{tabularx}
\end{table}

\begin{samepage}
Table~\ref{tab:suites}(a) gives the trial counts for~\emph{All}, \emph{Own} and~\emph{Joint} in Table~\ref{tab:main}. In Table~\ref{tab:suites}(b), we compare the schedules within each LIBERO~\citep{libero} suite using the metrics from Section~\ref{sec:mainresults}. Under the asynchronous schedule, mean episode time falls on all 40 tasks. The speedup persists in every suite when we restrict the comparison to trials solved under both schedules.\par
\end{samepage}

\begin{table}[ht]
\centering
\caption{Paired comparisons on LIBERO~\citep{libero} with 95\% bootstrap intervals~\citep{efron1993bootstrap}. The success rate gap is the rate under the full asynchronous schedule minus that under the reference schedule in the first column, in percentage points (pp).}
\label{tab:paired}
\small
\setlength{\tabcolsep}{8pt}
\begin{tabularx}{\linewidth}{Xrrcc}
\toprule
& \multicolumn{2}{c}{Trials solved under one schedule only} & & \\
\cmidrule(lr){2-3}
Schedule & Reference & Asynchronous & Success rate gap (pp) & Speedup ($\times$)\\
\midrule
Synchronous & 12 & 9 & $-0.15\;[-0.60,+0.30]$ & $1.45\;[1.43,1.46]$\\
Asynchronous w/o blending & 14 & 14 & $0.00\;[-0.50,+0.50]$ & $1.14\;[1.13,1.15]$\\
\bottomrule
\end{tabularx}
\end{table}
Table~\ref{tab:paired} compares the full asynchronous schedule with the synchronous baseline and with an asynchronous variant that disables only Motion Blending. The first comparison measures the overall speedup and the second isolates the contribution of blending. In each case, we divide the mean episode time of the reference schedule by that of the full schedule. We estimate uncertainty in the speedup and the success rate gap from 10,000 bootstrap samples~\citep{efron1993bootstrap}. For each sample, we draw 50 initial states per task with replacement, keeping the two runs for each state together. The 2.5th and 97.5th percentiles give the interval bounds.

For both references, the speedup interval lies above one and the interval for the success rate gap includes zero. The two asynchronous settings solve the same number of trials overall, although each solves some trials that the other does not.

\begin{table}[htbp]
\centering
\caption{Effects of early braking and Motion Blending on 2,000 LIBERO~\citep{libero} trials.}
\label{tab:responses}
\small
\setlength{\tabcolsep}{8pt}
\renewcommand{\arraystretch}{1.17}
\setlength{\aboverulesep}{0pt}
\setlength{\belowrulesep}{0pt}
\begin{tabular*}{\linewidth}{@{\extracolsep{\fill}}lrr>{\columncolor{asyncRow}}r}
\toprule
\rule{0pt}{2.15em}Metric & \llap{\shortstack[r]{w/o blending\\or early braking}} & \shortstack[r]{w/o\\blending} & \method{}\\
\midrule
Success rate (\%) & 99.15 & \textbf{99.30} & \textbf{99.30}\\
Execution steps & 170.43 & 171.11 & \textbf{149.29}\\
Idle time (s) & \textbf{0.447} & 0.453 & 0.456\\
\midrule
Episode time, \emph{All} (s) & 8.97 & 9.01 & \textbf{7.92}\\
Episode time, \emph{Own} (s) & 8.78 & 8.88 & \textbf{7.78}\\
Episode time, \emph{Joint} (s) & 8.71 & 8.79 & \textbf{7.71}\\
\midrule
No. of handoffs & 40,977 & 40,995 & 42,075\\
Distance decrease (\%) & 94.18 & \textbf{94.69} & 94.57\\
Distance increase $>3$\,mm (\%) & 2.29 & \textbf{1.67} & 1.68\\
\bottomrule
\end{tabular*}
\end{table}

\paragraph{Asynchronous variants.}
Table~\ref{tab:responses} separates the effects of early braking and Motion Blending by comparing three asynchronous settings on the same LIBERO trials. All three use Speculative Forecasting and Command Correction with speculative decoding. Starting with both early braking and Motion Blending disabled, we enable early braking in the second setting and add Motion Blending in the third.
We report episode times as in Section~\ref{sec:mainresults}, except that \emph{Joint} covers the 1,958 trials that all three variants solve. Across all three trial sets, mean episode time changes little when we enable early braking alone and falls when we add Motion Blending. The last two rows use all handoffs in each setting, including those preceded by a wait (Appendix~\ref{app:handoffs}).

\filbreak
\subsection{Waiting and Execution Across Benchmarks}
\label{app:timeparts}
\begin{table}[ht]
\centering
\caption{Mean idle and execution times per episode on three benchmarks~\citep{libero,plus,pro}. We include every turn of every trial and count braking as execution.}
\label{tab:breakdown}
\small
\setlength{\tabcolsep}{14pt}
\begin{tabularx}{\linewidth}{Xrrrr}
\toprule
& \multicolumn{2}{c}{Synchronous} & \multicolumn{2}{c}{Asynchronous}\\
\cmidrule(lr){2-3}\cmidrule(l){4-5}
LIBERO suite or benchmark & Idle time (s) & Execution time (s) & Idle time (s) & Execution time (s)\\
\midrule
Spatial & 3.079 & 6.280 & 0.340 & 5.840\\
Object & 3.250 & 6.700 & 0.386 & 6.076\\
Goal & 2.932 & 5.819 & 0.420 & 5.723\\
Long & 6.034 & 11.802 & 0.678 & 12.218\\
\midrule
LIBERO & 3.824 & 7.650 & 0.456 & 7.464\\
LIBERO-Plus & 4.297 & 8.616 & 0.548 & 8.964\\
LIBERO-PRO & 4.943 & 9.918 & 0.641 & 10.951\\
\bottomrule
\end{tabularx}
\end{table}

\begin{samepage}
Table~\ref{tab:breakdown} separates the mean episode times in Table~\ref{tab:main} into idle time and execution time under each schedule (Eq.~\eqref{eq:time}). We average over all trials and count the initial wait for $a_1$ as idle time. On LIBERO, switching from synchronous to asynchronous execution reduces both times. Shorter waits for the VLM account for most of the time saved. On \mbox{LIBERO-Plus} and \mbox{LIBERO-PRO}, execution time increases under the asynchronous schedule. Idle time falls by a larger amount, so episodes are still shorter on average.\par
\end{samepage}

\begin{samepage}
\phantomsection
\paragraph{Early transitions beyond the first motion.}
\label{app:responses}
At the first transition,~\mbox{\method{}} uses the same forecast with and without blending (Appendix~\ref{app:early}). An early switch can change the timing of the next observation and hence the subsequent forecasts. We therefore count how often~\mbox{\method{}} switches early across all turns on LIBERO.
The controller switches early on about three quarters of the turns that pass the command tests. In nearly a quarter of early transitions, the switch precedes the next observation. In the rest, both events occur on the same control step.\par
\end{samepage}

\subsection{Sensitivity to Forecast Latency}
\label{sec:latency}

Asynchronous VLA policies need the next action chunk before the current one runs out~\citep{smolvla,rtc,rtctrain}. New observations can help correct stale actions~\citep{a2c2}. For Motion Blending, the controller needs the next target before the EEF slows to a stop. The target switch can precede the next observation, so a forecast arriving after that observation would miss the recorded switch. We vary $N_t$ in Eq.~\eqref{eq:residual} while keeping the recorded observation times fixed. If forecasting took twice as long, the forecast would arrive after the next observation in 96.4\% of the early transitions in Appendix~\ref{app:responses}.
\end{document}